\documentclass[conference]{IEEEtran}

\usepackage{subcaption}
\usepackage{booktabs}
\usepackage{multirow}
\usepackage{graphicx}
\usepackage{amsmath}
\usepackage{array}
\usepackage{bm}
\usepackage{balance}
\usepackage{longtable}
\usepackage{enumitem}
\usepackage[font=small]{caption}
\usepackage{amsfonts} \usepackage{url} \usepackage{xcolor} \newcommand{\rev}[1]{#1}
\AddToHookNext{shipout/foreground}{\put(0pt,-10.35in){\makebox[\paperwidth][c]{\parbox[t]{\textwidth}{\normalfont\footnotesize \textcopyright~2027 IEEE. Personal use of this material is permitted. Permission from IEEE must be obtained for all other uses, in any current or future media, including reprinting/republishing this material for advertising or promotional purposes, creating new collective works, for resale or redistribution to servers or lists, or reuse of any copyrighted component of this work in other works.}}}}
\begin{document}

\title{Impact of Viewpoint Optimality and Localization Accuracy on UAV-based 3D Gaussian Splatting}
\author{
\IEEEauthorblockN{
Joan Bernaus Casades\'us\IEEEauthorrefmark{1}, 
Daniel Johannes Bugelnig\IEEEauthorrefmark{2}, 
Xavier Costa-P\'erez\IEEEauthorrefmark{1}\IEEEauthorrefmark{3}\IEEEauthorrefmark{4},
Bernhard Rinner\IEEEauthorrefmark{2}, 
Filip Lemic\IEEEauthorrefmark{1}\IEEEauthorrefmark{5}}
\IEEEauthorblockA{\IEEEauthorrefmark{1}AI-driven Systems Lab, i2CAT Foundation, Spain (email: \{name.surname\}@i2cat.net)}
\IEEEauthorblockA{\IEEEauthorrefmark{2}University of Klagenfurt, Austria (email: \{name.surname\}@aau.at)}
\IEEEauthorblockA{\IEEEauthorrefmark{3}NEC Laboratories Europe, Germany}
\IEEEauthorblockA{\IEEEauthorrefmark{4}Catalan Institution for Research and Advanced Studies (ICREA), Spain}
\IEEEauthorblockA{\IEEEauthorrefmark{5}Faculty of Electrical Engineering and Computing, University of Zagreb, Croatia}
\vspace{-8mm}}

\maketitle

\begin{abstract}
Active 3D reconstruction of physical objects using small uncrewed aerial vehicles (UAVs) should operate under their strict limits on battery life, flight time, and onboard computation. Reconstruction quality depends on image quantity but also on their information value. Under a limited observation budget, the evolving model must guide acquisition decisions.
Letting the model guide acquisition involves three joint decisions, i.e., identifying geometrically consistent images, focusing the reconstruction on the object for online fitting, and utilizing model uncertainty to select optimal next viewpoints. Our approach flies a structured initialization trajectory, validating resulting images regionally. A masked 3D Gaussian Splatting (3DGS) representation of the object is fitted, and parameter-space uncertainty, derived from the Fisher information, scores candidate viewpoints by expected contribution. The highest-scoring viewpoints are then selected as the UAV's next waypoints.
Evaluated using a small UAV testbed, our \rev{D-optimality-driven} viewpoint selection \rev{outperforms} a uniform baseline \rev{in most configurations} across imaging modalities, initialization densities, and budgets. We build on our pipeline in which restricting 3DGS to the target object makes online fitting feasible, while regional validation improves all reconstruction metrics despite admitting fewer images. We evaluate the \rev{system under two localization setups of different accuracy}. We demonstrate that D-optimality emerges as the most stable selection criterion across regimes, and its advantage \rev{is observed under both} centimeter-level radio (UWB) and sub-millimeter visual-based (OptiTrack) localization.
\end{abstract}


\section{Introduction}
\label{sec:introduction}

Autonomous 3D reconstruction with small uncrewed aerial vehicles (UAVs) is increasingly used for industrial inspection, cultural heritage digitization, and digital twin generation. By capturing images from diverse viewpoints, UAVs enable flexible acquisition where manual capture is difficult. This mobility is constrained by battery capacity, mission duration, and onboard computation. Indiscriminately collecting redundant views wastes the observation budget and often degrades final reconstruction quality relative to strategies that prioritize informative measurements~\cite{bugelnig2026adaptive}.

These constraints motivate adaptive reconstruction in which the evolving 3D model guides the acquisition process. Rather than following a fixed trajectory, the UAV allocates its remaining budget to positions where additional measurements are expected to maximize the reconstruction quality. This spatial decision problem involves evaluating candidate viewpoints based on location, orientation, visibility, and expected uncertainty reduction. Producing the reconstruction with an uncertainty estimate serves both to inform about reconstruction reliability and to drive dynamic trajectory adaptation.

Solving this issue online requires a scene representation that can be fitted from initial observations and queried for uncertainty rapidly. Neural Radiance Fields (NeRF) \cite{mildenhall2020nerf} established learned representations for novel-view synthesis, but slow volumetric rendering makes in-mission use impractical. 3D Gaussian Splatting (3DGS) \cite{kerbl2023gaussian} overcomes this through explicit primitives and differentiable rasterization. However, standard 3DGS models the entire scene, which inflates fitting and uncertainty estimation costs with background primitives irrelevant to the acquisition decision. Restricting the representation to the target object is crucial for computational viability under UAV constraints and for keeping uncertainty localized.

Turning object-centric uncertainty into an active strategy introduces additional challenges. Unlike offline evaluations \cite{jiang2024fisherrf,li2025ougs,wilson2025popgs}, UAV missions require incremental model fitting from acquired observations. In addition, candidate viewpoints planned in the UAV world frame must be aligned with the Structure-from-Motion (SfM) frame. Finally, small UAV-originating images may lack sufficient geometric consistency, making acquisition quality as critical as quantity.

\suppressfloats[t] \begin{figure}[t] \centering \includegraphics[width=0.92\columnwidth]{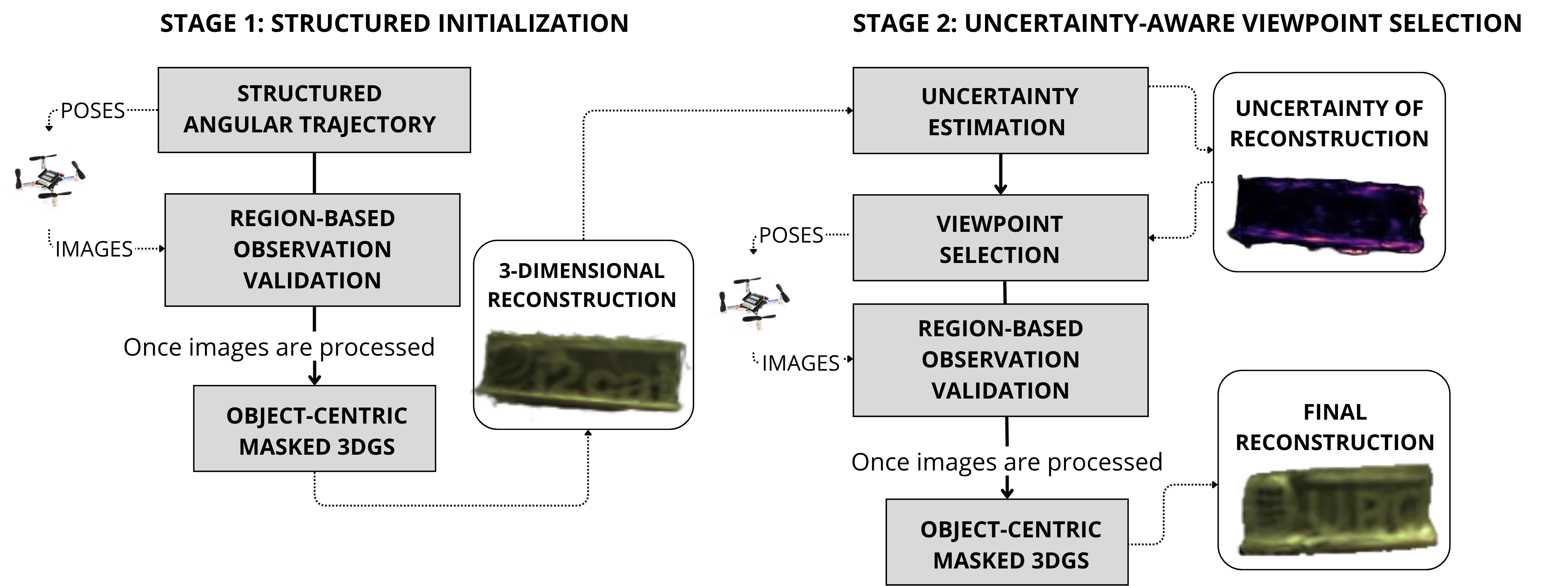} \caption{Proposed object-centric active 3D reconstruction pipeline.} \label{fig:system} \vspace{-5mm} \end{figure} 
\begin{figure*}[!t] \centering \includegraphics[width=\textwidth]{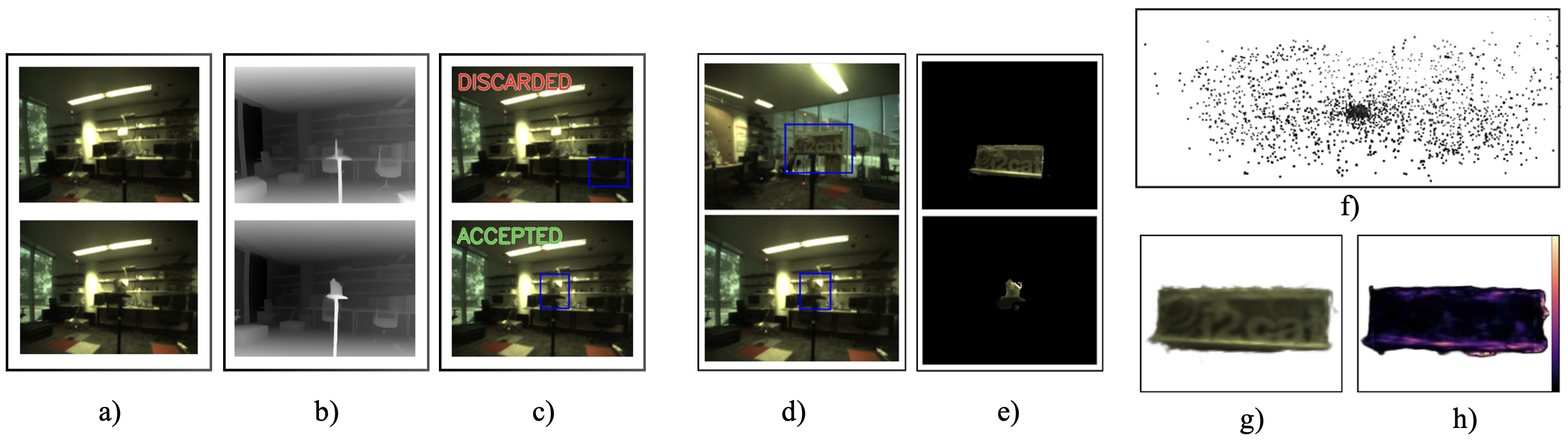} \caption{(a-c) Region-based observation validation. (a) Raw observations from the same angular region; (b) Depth-based object localization. (c) Acceptance decision based on feature matching within the bounding box. (d-h) Object-centric reconstruction and uncertainty estimation pipeline. (d) Input observations with bounding boxes. (e) Segmentation masks of the accepted target. (f) SfM point cloud estimated from the raw images. (g) Masked 3DGS reconstruction trained jointly from (e) and (f). (h) Parameter-space uncertainty map rendered in image space.} \label{fig:pipeline} \vspace{-2mm} \end{figure*} 
This paper addresses these issues by proposing a pipeline that i) performs a structured initialization flight, ii) validates observations regionally, iii) trains a masked 3DGS model, iv) aligns UAV-frame candidate poses, v) estimates parameter-space uncertainty, and vi) selects informative viewpoints. Results in~\cite{casadesus2026sigspatial} show that restricting 3DGS reduces Gaussian primitives by up to $\sim$12$\times$ and accelerates initialization fitting by up to 2.2$\times$, and that regional validation improves metrics with fewer images. D-optimality emerges as the most robust view-selection criterion, outperforming uniform acquisition \rev{in most configurations} under both radio (UWB) and visual (OptiTrack) localization. Building upon our findings in~\cite{casadesus2026sigspatial}, which established the viability of the object-centric masked 3DGS pipeline and D-optimality viewpoint selection under UAV constraints, this work \rev{makes two new contributions. First, we evaluate how the density of the structured initialization flight affects the margin left for active trajectory adaptation. Second, we evaluate the pipeline with sub-millimeter optical tracking in addition to centimeter-level UWB positioning.}
\vspace{-1mm}
\section{Related Work}
\label{sec:related-work}

\subsubsection{Autonomous 3D Acquisition}
Autonomous 3D data acquisition is used where manual capture is costly, including infrastructure inspection \cite{maboudi2023review}, cultural heritage \cite{remondino2010heritage}, and digital-twin generation \cite{hepp2019plan3d}. Platforms operate under resource constraints, and uniform strategies often oversample covered regions. Coverage path planning \cite{cabreira2019survey} ensures spatial exploration via cell decomposition, while next-best-view formulations \cite{scott2003view,bircher2016receding} maximize geometric utility. Both improve spatial coverage but are weakly coupled to the reconstruction model. 

Uncertainty-aware acquisition \rev{assesses} reconstruction quality during the \rev{mission, which} is vital for constrained robots in single-access environments \cite{khaloo2018dam}. Fitting models online transforms acquisition into an adaptive mission. While applicable to ground \cite{hu2023ugv}, underwater \cite{Hernandez2016Underwater}, and surface vehicles \cite{han2019usv}, UAV constraints are \rev{acute} \cite{maboudi2023review, cabreira2019survey}, and UAVs provide overhead viewpoints ground platforms cannot match \cite{gomezraya2025experimental, bugelnig2026adaptive, veresvitalyos2025neural}. 

\subsubsection{Neural Scene Representations}
Neural scene representations encode geometry in learnable parameters. NeRF~\cite{mildenhall2020nerf} achieved high fidelity but required long training times. Subsequent work reduced this cost: Mip-NeRF 360~\cite{barron2022mipnerf} improved anti-aliasing, Plenoxels~\cite{fridovich2022plenoxels} used sparse voxel grids, Instant-NGP~\cite{muller2022instant} utilized hash encoding, and TensoRF~\cite{chen2022tensorf} factorized radiance fields. 3DGS~\cite{kerbl2023gaussian} furthers this via explicit Gaussian primitives rendered through differentiable rasterization. 

We use 3DGS due to its state-of-the-art performance at training speeds fast enough for mission constraints~\cite{gomezraya2025experimental}. However, standard 3DGS wastes primitives on background. Masked 3DGS~\cite{jensen2024masked} restricts training using segmentation masks, producing a compact model. We adopt this to keep fitting within budget and ensure uncertainty scores concentrate on the object. 

\subsubsection{Uncertainty-Driven View Selection}
Image-based predictors like PUN~\cite{zhang2025pun} and NeU-NBV~\cite{jin2023neunbv} estimate uncertainty from images, which decouples scores from the model. Model-driven methods derive signals from the reconstruction itself. ActiveNeRF~\cite{pan2022activenerf} implemented this on NeRF, but rendering remains slow. FisherRF~\cite{jiang2024fisherrf} and POp-GS~\cite{wilson2025popgs} apply this to 3DGS via Fisher information and optimal experimental design. 

These methods operate at the scene level and hence dilute the target score. OUGS~\cite{li2025ougs} mitigates this via semantic masks, but the underlying reconstruction remains scene-wide. In our preliminary work~\cite{casadesus2026sigspatial} (nb., a poster abstract), we mitigated this by restricting the reconstruction itself to the target via masked 3DGS, ensuring both the model and its Fisher-based uncertainty are concentrated on the target object from the outset. This paper extends that architecture by comprehensively evaluating the impact of varying initialization densities on the active planning budget, and by \rev{testing it with centimeter-level radio and sub-millimeter visual positioning}.

\section{Uncertainty-Aware Viewpoint Selection}
\label{sec:proposed-system}

\subsection{Problem Formulation}
Let $\mathcal{V}=\{v_{1},...,v_{N}\}$ denote candidate viewpoints defined by 3D position and orientation in the world frame. With a validated observation set $\mathcal{T}$ and a budget $K$, the system selects a subset $S\subset\mathcal{V}$, $|S|=K$, maximizing expected reconstruction improvement. The 3DGS model parameter vector $\theta$ stacks position $\mu\in\mathbb{R}^{3}$, log-scale $s\in\mathbb{R}^{3}$, rotation $q\in\mathbb{R}^{4}$, opacity $\alpha\in\mathbb{R}$, DC color $c_{0}\in\mathbb{R}^{3}$, and \rev{spherical harmonics}.

The selected batch should observe poorly constrained parts of the object while covering diverse parameter regions to avoid redundancy. This requires restricting the reconstruction to the target, verifying geometric consistency, aligning UAV and SfM \rev{frames, and re-scoring} candidates as the batch grows.

\subsection{Pipeline Overview}
The wirelessly-offloaded framework operates in \rev{two stages} (Figure~\ref{fig:system}). First, the UAV acquires a structured initialization trajectory, resulting in images that are validated and used to fit an initial masked 3DGS model. Second, this model estimates parameter-level uncertainty to select the next batch of acquisitions, validate new images, and fit the final reconstruction.

\subsubsection{Region-Based Observation Validation}
Validation operates on geometrically comparable views within defined angular regions (see Figure~\ref{fig:pipeline}a). It locates the object by estimating monocular depth with Depth Anything V2 \cite{yang2024depth}, extracting a bounding box via percentile thresholding (Figure~\ref{fig:pipeline}b). Geometric verification is then performed within this box (Figure~\ref{fig:pipeline}c): SuperPoint \cite{detone2018superpoint} detects keypoints, and SuperGlue \cite{sarlin2020superglue} matches them. By aggressively masking out the background prior to feature matching, we prevent extraneous environmental keypoints from generating false-positive alignments and inflating inlier counts. \rev{Thus, only} high-quality, target-centric images seed the initial model. Correspondences are filtered with RANSAC \cite{fischler1981ransac}, and inliers determine image retention. 

\subsubsection{Object-Centric 3D Reconstruction}
Camera poses and a sparse point cloud are estimated with SfM on raw images (Figure~\ref{fig:pipeline}d,f). Segmentation masks are generated using SAM2 \cite{ravi2025sam} prompted with validated bounding boxes (Figure~\ref{fig:pipeline}e). The masks focus photometric supervision on the object and regularize opacity outside to train the masked 3DGS reconstruction (Figure~\ref{fig:pipeline}g). For image $I_{i}$ with parameters $\Pi_{i}$, synthesized image $\hat{I}_{i}$, and opacity $\hat{A_{i}}$, the loss is:
\begin{equation}
\mathcal{L}^{(i)}=\mathcal{L}_{rgb}^{(i)}+\lambda_{mask}\mathcal{L}_{mask}^{(i)}
\end{equation}
where $\mathcal{L}_{rgb}^{(i)}$ combines $\ell_{1}$ and SSIM losses. The regularizer is:
\begin{equation}
\begin{aligned}
\mathcal{L}_{mask}^{(i)}=&\|(\hat{A}_{i}-\mathbf{1})M_{i}\|_{1}+\|\hat{A}_{i}(\mathbf{1}-M_{i})\|_{1} \\
&+\|(\hat{I}_{i}-c_{b}\mathbf{1})(\mathbf{1}-M_{i})\|_{1},
\end{aligned}
\end{equation}
which pushes opacity to zero outside the mask $M_{i}$ and pulls background colors to $c_{b}$, \rev{concentrating primitives on the target}. 

\subsubsection{Uncertainty Estimation and Viewpoint Selection}
Candidate viewpoints are sampled over the hemisphere. A similarity transform $T_{w\rightarrow sfm}$, estimated from known UAV poses and SfM-registered cameras \cite{veresvitalyos2025neural}, maps candidate poses into the SfM frame. Because this mapping fundamentally relies on the precision of the known UAV poses, evaluating the system under different positioning modalities (e.g., UWB vs. OptiTrack) is crucial for assessing how localization accuracy impacts the real-world reliability of the active viewpoint scores. Under a Gaussian observation model, the Fisher information matrix coincides with the Gauss-Newton Hessian $H=J^{\top}J$. This parameter-space uncertainty can be rendered in image space to drive view selection (Figure~\ref{fig:pipeline}h). We adopt a diagonal approximation \rev{with} a prior $\lambda_{\theta}$. The prior Hessian $H^{-}$ is:
\begin{equation}
H^{-}=\sum_{i\in\mathcal{T}}\text{diag}(J_{i}^{\top}J_{i})+\lambda_{\theta}I.
\end{equation}
For a candidate $v$, its Hessian contribution is computed solely from the model and pose:
\begin{equation}
H_{v}=\text{diag}(J_{v}^{\top}J_{v}), \quad J_{v}=\left.\frac{\partial f}{\partial\theta}\right|_{\theta^{\star},\Pi_{v}}
\end{equation}
Incorporating the candidate yields $H_{v}^{+}=H^{-}+H_{v}$ and covariance $\Sigma_{v}\approx(H_{v}^{+})^{-1}$. We evaluate $p$-optimality criteria \cite{jiang2024fisherrf, wilson2025popgs}\rev{, following the naming of~\cite{wilson2025popgs}}:
\begin{itemize}
    \item \textbf{T-optimality:} Minimizes $\text{tr}\, \Sigma_{v}$, \rev{reducing average variance.}
    \item \textbf{A-optimality:} Minimizes $(\text{tr}\, \Sigma_{v}^{-1})^{-1}$, \rev{maximizing $\text{tr}\, H_{v}^{+}$.}
    \item \textbf{D-optimality:} Minimizes $|\Sigma_{v}|$, reducing the joint uncertainty ellipsoid volume.
    \item \textbf{E-optimality:} Minimizes $\lambda_{max}\Sigma_{v}$, reducing maximum uncertainty across parameter combinations.
\end{itemize} 

Candidates are selected greedily. At step $j$, the best candidate is committed:
\begin{equation}
v_{j}=\arg\max_{v\in\mathcal{V}\setminus S}s(H_{v},H^{(j-1)}), \quad H^{(j)}=H^{(j-1)}+H_{v_{j}}
\end{equation}
\rev{The score $s$ is the negative of the chosen criterion, evaluated at $\Sigma_{v}=(H^{(j-1)}+H_{v})^{-1}$. For D-optimality, this is equivalent to $s=\sum_{k}\log(1+H_{v,k}/H^{(j-1)}_{k})$, where $k$ indexes the diagonal entries. The FisherRF baseline uses $s=\text{tr}(H_{v}(H^{(j-1)})^{-1})$~\cite{jiang2024fisherrf}. After each selection, the remaining candidates are re-scored with the updated $H^{(j)}$. Parameters already observed by the selected viewpoints have larger entries in $H^{(j)}$, so observing them again adds less to the score. This penalizes redundant viewpoints. The exception is A-optimality, whose ranking depends only on $\text{tr}(H_{v})$ and not on earlier selections.} A nearest-neighbor heuristic \rev{orders the viewpoints}.

\section{Performance Evaluation}

\subsection{Evaluation Methodology}

\begin{figure}[!t]
    \centering
    \begin{subfigure}[b]{0.49\columnwidth}
        \centering
        \includegraphics[width=\linewidth]{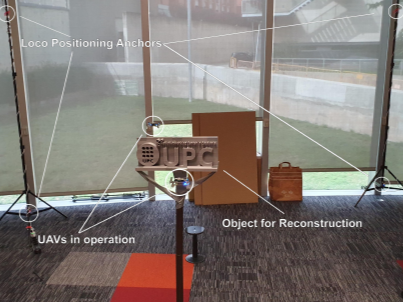}
        \caption{Loco UWB-supported setup.}
        \label{fig:testbed_uwb}
    \end{subfigure}
    \hfil
    \begin{subfigure}[b]{0.49\columnwidth}
        \centering
        \includegraphics[width=\linewidth]{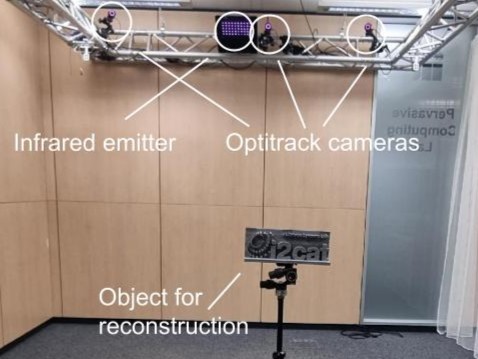}
        \caption{OptiTrack-supported setup.}
        \label{fig:testbed_optitrack}
    \end{subfigure}
    \caption{Indoor deployments for image acquisition, with the Crazyflie UAV flying around the target object within each localization volume. (a) UWB radio localization. (b) OptiTrack localization.}
    \label{fig:testbed}
    \vspace{-2mm}
\end{figure}

\begin{table*}[!t]
\centering
\caption{Per-strategy performance (mean $\pm$ std) by initialization density $r$, aggregated over $\bm{K \in \{20, 40, 60, 80, 100\}}$ and 3 repetitions per configuration (15 runs per cell). Best mean performance per $\bm{r}$ and metric is printed in bold.}
\label{tab:per_density}
\tiny
\setlength{\tabcolsep}{4pt}
\begin{tabular}{lcccccccccccc}
\toprule
& \multicolumn{3}{c}{$r=5$} & \multicolumn{3}{c}{$r=10$} & \multicolumn{3}{c}{$r=15$} & \multicolumn{3}{c}{$r=20$} \\
\cmidrule(lr){2-4}\cmidrule(lr){5-7}\cmidrule(lr){8-10}\cmidrule(lr){11-13}
RGB & PSNR$\uparrow$ & SSIM$\uparrow$ & LPIPS$\downarrow$ & PSNR$\uparrow$ & SSIM$\uparrow$ & LPIPS$\downarrow$ & PSNR$\uparrow$ & SSIM$\uparrow$ & LPIPS$\downarrow$ & PSNR$\uparrow$ & SSIM$\uparrow$ & LPIPS$\downarrow$ \\
\midrule
FisherRF & 31.41\,$\pm$\,0.39 & 0.9723\,$\pm$\,0.0018 & 0.0350\,$\pm$\,0.0014 & 31.06\,$\pm$\,0.15 & \textbf{0.9692\,$\pm$\,0.0009} & \textbf{0.0373\,$\pm$\,0.0008} & 31.59\,$\pm$\,0.12 & \textbf{0.9731\,$\pm$\,0.0005} & 0.0339\,$\pm$\,0.0005 & 31.72\,$\pm$\,0.07 & \textbf{0.9739\,$\pm$\,0.0003} & 0.0345\,$\pm$\,0.0003 \\
A-opt & 31.26\,$\pm$\,0.20 & 0.9716\,$\pm$\,0.0014 & 0.0355\,$\pm$\,0.0009 & 31.03\,$\pm$\,0.13 & 0.9690\,$\pm$\,0.0008 & 0.0376\,$\pm$\,0.0006 & 31.56\,$\pm$\,0.10 & 0.9730\,$\pm$\,0.0004 & 0.0342\,$\pm$\,0.0004 & 31.71\,$\pm$\,0.06 & 0.9737\,$\pm$\,0.0002 & 0.0347\,$\pm$\,0.0003 \\
T-opt & \textbf{31.63\,$\pm$\,0.45} & \textbf{0.9725\,$\pm$\,0.0023} & \textbf{0.0333\,$\pm$\,0.0013} & \textbf{31.09\,$\pm$\,0.07} & 0.9691\,$\pm$\,0.0005 & 0.0377\,$\pm$\,0.0003 & 31.48\,$\pm$\,0.07 & 0.9728\,$\pm$\,0.0003 & \textbf{0.0337\,$\pm$\,0.0003} & 31.55\,$\pm$\,0.06 & 0.9732\,$\pm$\,0.0002 & 0.0348\,$\pm$\,0.0004 \\
D-opt & 31.49\,$\pm$\,0.26 & \textbf{0.9725\,$\pm$\,0.0017} & 0.0346\,$\pm$\,0.0011 & 31.05\,$\pm$\,0.13 & 0.9691\,$\pm$\,0.0010 & \textbf{0.0373\,$\pm$\,0.0010} & \textbf{31.60\,$\pm$\,0.06} & \textbf{0.9731\,$\pm$\,0.0004} & \textbf{0.0337\,$\pm$\,0.0003} & \textbf{31.73\,$\pm$\,0.08} & 0.9738\,$\pm$\,0.0003 & \textbf{0.0344\,$\pm$\,0.0004} \\
E-opt & 31.33\,$\pm$\,0.10 & 0.9714\,$\pm$\,0.0006 & 0.0350\,$\pm$\,0.0006 & 31.02\,$\pm$\,0.18 & 0.9690\,$\pm$\,0.0011 & 0.0385\,$\pm$\,0.0009 & 31.53\,$\pm$\,0.11 & 0.9728\,$\pm$\,0.0004 & 0.0350\,$\pm$\,0.0003 & 31.58\,$\pm$\,0.04 & 0.9732\,$\pm$\,0.0002 & 0.0355\,$\pm$\,0.0001 \\
Uniform & 31.09\,$\pm$\,0.15 & 0.9709\,$\pm$\,0.0011 & 0.0352\,$\pm$\,0.0012 & 31.02\,$\pm$\,0.16 & \textbf{0.9692\,$\pm$\,0.0010} & 0.0381\,$\pm$\,0.0009 & 31.39\,$\pm$\,0.04 & 0.9727\,$\pm$\,0.0002 & 0.0346\,$\pm$\,0.0004 & 31.70\,$\pm$\,0.08 & 0.9736\,$\pm$\,0.0004 & 0.0349\,$\pm$\,0.0003 \\
\midrule
BW & PSNR$\uparrow$ & SSIM$\uparrow$ & LPIPS$\downarrow$ & PSNR$\uparrow$ & SSIM$\uparrow$ & LPIPS$\downarrow$ & PSNR$\uparrow$ & SSIM$\uparrow$ & LPIPS$\downarrow$ & PSNR$\uparrow$ & SSIM$\uparrow$ & LPIPS$\downarrow$ \\
\midrule
FisherRF & 28.03\,$\pm$\,0.36 & 0.9671\,$\pm$\,0.0021 & 0.0363\,$\pm$\,0.0013 & \textbf{28.67\,$\pm$\,0.13} & \textbf{0.9702\,$\pm$\,0.0009} & \textbf{0.0351\,$\pm$\,0.0007} & 28.98\,$\pm$\,0.16 & 0.9723\,$\pm$\,0.0007 & 0.0333\,$\pm$\,0.0005 & 29.24\,$\pm$\,0.07 & 0.9722\,$\pm$\,0.0005 & \textbf{0.0323\,$\pm$\,0.0009} \\
A-opt & 27.91\,$\pm$\,0.33 & 0.9662\,$\pm$\,0.0024 & 0.0370\,$\pm$\,0.0015 & 28.32\,$\pm$\,0.20 & 0.9687\,$\pm$\,0.0012 & 0.0364\,$\pm$\,0.0008 & 28.78\,$\pm$\,0.10 & 0.9709\,$\pm$\,0.0009 & 0.0338\,$\pm$\,0.0006 & 29.15\,$\pm$\,0.04 & 0.9718\,$\pm$\,0.0003 & 0.0329\,$\pm$\,0.0006 \\
T-opt & 27.80\,$\pm$\,0.31 & 0.9668\,$\pm$\,0.0019 & 0.0371\,$\pm$\,0.0006 & 28.46\,$\pm$\,0.09 & 0.9701\,$\pm$\,0.0007 & 0.0359\,$\pm$\,0.0006 & 28.91\,$\pm$\,0.18 & 0.9712\,$\pm$\,0.0007 & 0.0339\,$\pm$\,0.0005 & \textbf{29.30\,$\pm$\,0.04} & 0.9722\,$\pm$\,0.0003 & \textbf{0.0323\,$\pm$\,0.0008} \\
D-opt & \textbf{28.07\,$\pm$\,0.31} & \textbf{0.9676\,$\pm$\,0.0019} & \textbf{0.0360\,$\pm$\,0.0013} & 28.65\,$\pm$\,0.12 & 0.9701\,$\pm$\,0.0008 & 0.0354\,$\pm$\,0.0006 & \textbf{29.02\,$\pm$\,0.12} & \textbf{0.9724\,$\pm$\,0.0006} & \textbf{0.0328\,$\pm$\,0.0005} & 29.24\,$\pm$\,0.08 & 0.9722\,$\pm$\,0.0005 & 0.0324\,$\pm$\,0.0010 \\
E-opt & 28.05\,$\pm$\,0.22 & 0.9664\,$\pm$\,0.0014 & 0.0373\,$\pm$\,0.0009 & \textbf{28.67\,$\pm$\,0.10} & 0.9699\,$\pm$\,0.0008 & 0.0353\,$\pm$\,0.0007 & 28.72\,$\pm$\,0.17 & 0.9700\,$\pm$\,0.0009 & 0.0350\,$\pm$\,0.0008 & 29.19\,$\pm$\,0.07 & \textbf{0.9723\,$\pm$\,0.0003} & \textbf{0.0323\,$\pm$\,0.0005} \\
Uniform & 28.02\,$\pm$\,0.17 & 0.9667\,$\pm$\,0.0009 & 0.0365\,$\pm$\,0.0006 & 28.41\,$\pm$\,0.15 & 0.9693\,$\pm$\,0.0006 & 0.0357\,$\pm$\,0.0007 & 28.73\,$\pm$\,0.09 & 0.9707\,$\pm$\,0.0006 & 0.0338\,$\pm$\,0.0003 & 29.20\,$\pm$\,0.04 & 0.9720\,$\pm$\,0.0002 & 0.0326\,$\pm$\,0.0003 \\
\bottomrule
\end{tabular}
\vspace{-1mm}
\end{table*}

\begin{figure*}[t]
    \centering
    \begin{subfigure}{0.9\linewidth}
    \centering
        \includegraphics[width=0.87\linewidth]{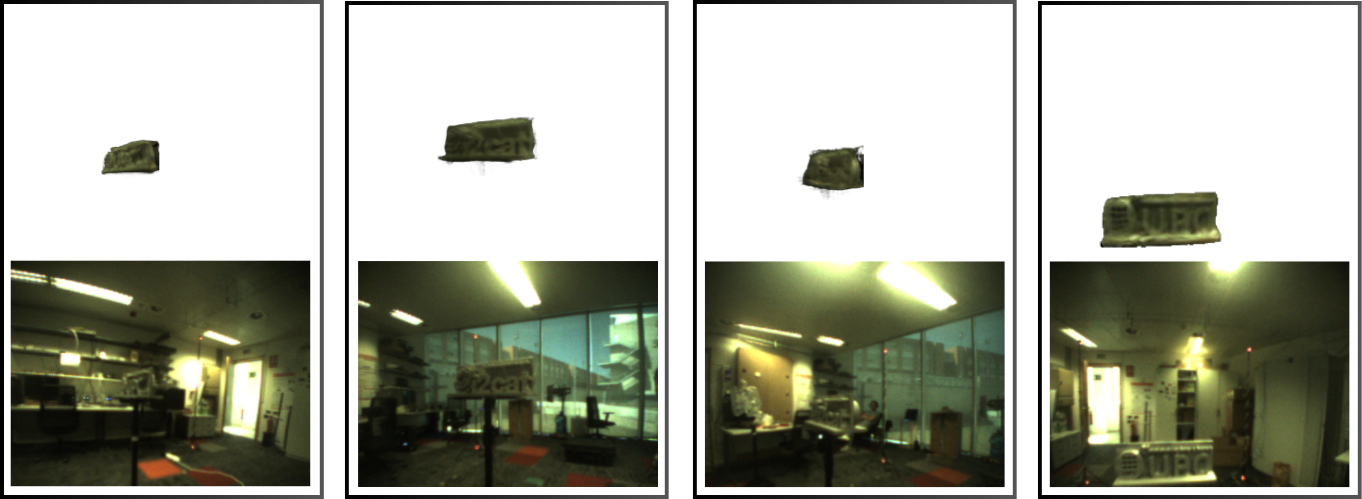}
        \caption{RGB modality and Loco-based UWB UAV localization}
            \end{subfigure}
    \begin{subfigure}{0.9\linewidth}
    \centering
        \includegraphics[width=0.87\linewidth]{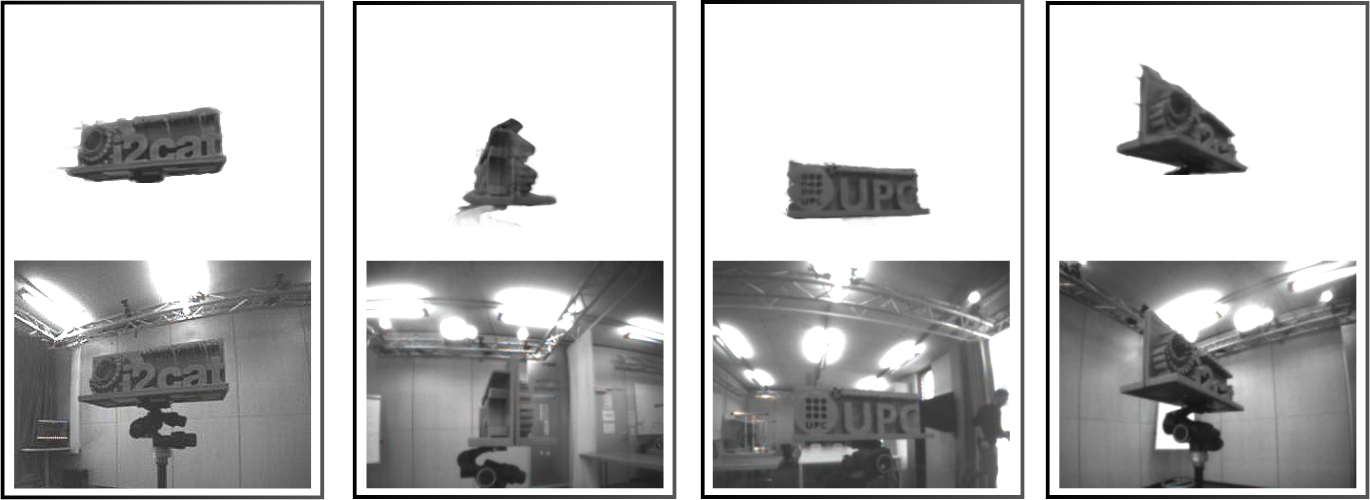}
        \caption{BW modality and OptiTrack-based visual motion capture UAV localization}
            \end{subfigure}
            
    \caption{Qualitative reconstruction at $\bm{r=15}$, $\bm{K=60}$ under D-optimality: a) RGB modality / UWB localization; b) BW modality / OptiTrack localization; 3DGS renders from held-out views (top) and corresponding ground-truth captures (bottom).}
    \label{fig:qualitative}
    \vspace{-3mm}
\end{figure*}

In the evaluations, we utilize a small-UAV reconstruction testbed \cite{veresvitalyos2025neural} carrying real flight artifacts. The platform is a Crazyflie 2.1 nano-UAV communicating with a base station. Two localization systems are compared (cf., Figure~\ref{fig:testbed}), i.e., a UWB-based Loco system providing sub-decimeter accuracy \cite{gomezraya2025experimental, bugelnig2026adaptive}, and an OptiTrack motion-capture system providing sub-millimeter accuracy~\cite{furtado2019comparative}. The target object is a 3D-printed structure ($54.7\times20.3\times20.9~\text{cm}^{3}$). An image dataset of 432 RGB/BW images was captured via circular passes. The system selects $K$ virtual viewpoints and maps them to the nearest real images in this pool, preserving actual sensing artifacts. \rev{The viewpoint selection is thus evaluated offline, without the positioning errors of a closed-loop UAV flight.} 

We compare T-, A-, D-, and E-optimality against FisherRF and a uniform baseline across RGB/BW modalities, initialization densities ($r\in\{5, 10, 15, 20\}$ regions), and acquisition budgets ($K\in\{20, 40, 60, 80, 100\}$). Performance is assessed via SSIM, PSNR, and LPIPS \cite{zhang2018lpips}.

\subsection{System Optimization and Initialization}
Table~\ref{tab:per_density} details the observed performance by initialization density $r$. 
T-optimality leads at sparse initialization ($r=5$) \rev{on the RGB modality}, but D-optimality remains stable across regimes, leading BW SSIM at \rev{two} of four $r$ values. As $r$ grows, the highest scores are reached with \rev{fewer} viewpoints ($K=60$ rather than $100$ at $r=15$). At $r=10$ on the BW modality, D-optimality and FisherRF continue improving up to $K=100$, while Uniform peaks at $K=60$ and drops as redundant viewpoints accumulate. The largest gap appears at $r=15$ BW, where D-optimality reaches 0.9724 against Uniform's 0.9707. D-optimality always peaks higher~\cite{casadesus2026sigspatial}.

\subsection{Optimized System Performance and Setup Reproducibility}

As shown in Figure~\ref{fig:qualitative}a, object-centric renders from held-out viewpoints for the $r=15$, $K=60$ configuration under D-optimality using UWB localization preserve object geometry, texture, and labeling across viewing directions, while the masked formulation suppresses background clutter.

\begin{figure}[!t]
    \centering
        \begin{subfigure}{0.99\linewidth}
        \centering
        \includegraphics[width=\linewidth]{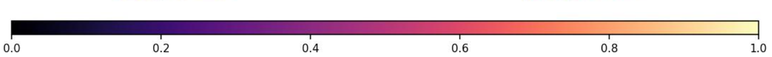}
    \end{subfigure}
    
    \vspace{1pt}

    \begin{subfigure}[t]{0.46\linewidth}
        \centering
        \includegraphics[height=2.0cm,keepaspectratio]{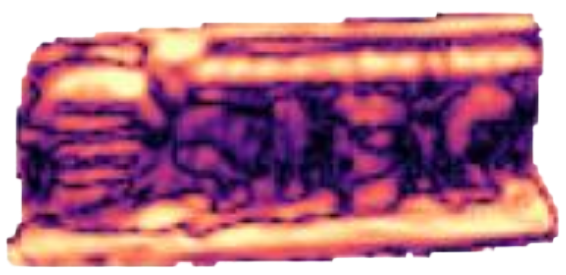}
        \caption{}
        \label{fig:cand-unc-early}
    \end{subfigure}
    \hspace{8pt}
    \begin{subfigure}[t]{0.46\linewidth}
        \centering
        \includegraphics[height=2.0cm,keepaspectratio]{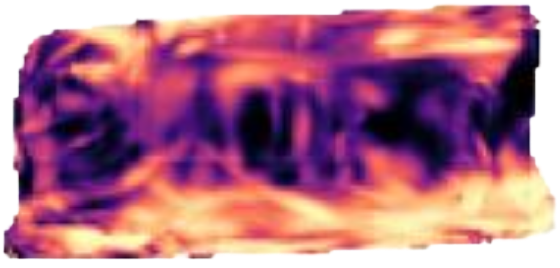}
        \caption{}
        \label{fig:cand-unc-refined}
    \end{subfigure}
    \begin{subfigure}[t]{0.46\linewidth}
        \centering
        \includegraphics[height=2.1cm,keepaspectratio]{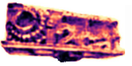}
        \caption{}
        \label{fig:cand-unc-early2}
    \end{subfigure}
    \begin{subfigure}[t]{0.46\linewidth}
        \centering
        \includegraphics[height=2.1cm,keepaspectratio]{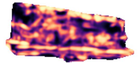}
        \caption{}
        \label{fig:cand-unc-refined2}
    \end{subfigure}
    \hspace{5pt}
    \caption{Real uncertainty vs.~FIM-based uncertainty for a test view: a-b) UWB localization; c-d) OptiTrack localization; a,c) $\bm{\ell_1}$ distance between render and ground-truth; b,d) uncertainty from the diagonal Fisher information of the Gaussian parameters, projected to image space. All maps rank-normalized within the view to $\bm{[0,1]}$ (shared color scale above).}
    \label{fig:candidate-evaluation}
    \vspace{-2mm}
\end{figure}

To visualize parameter-space uncertainty, diagonal Hessian entries are aggregated and rasterized. As illustrated in Figure~\ref{fig:candidate-evaluation}, the close correspondence between actual reconstruction error and predicted uncertainty \rev{suggests} that Fisher-based uncertainty tracks where the reconstruction is inaccurate.

\begin{figure}[!t]
    \centering
    \includegraphics[width=\linewidth]{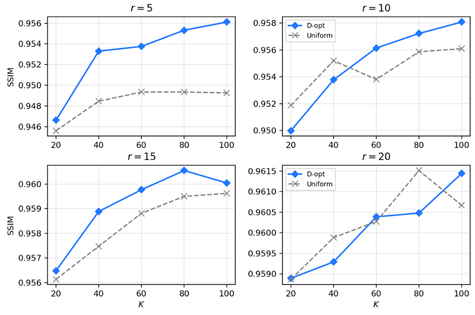}
    \caption{SSIM as a function of per-batch acquisition budget $\bm{K}$ for each initialization density $\bm{r}$ with OptiTrack localization, comparing D-optimality against the uniform baseline.}
    \label{fig:optitrack_ssim}
\end{figure}

The accuracy of the similarity transform mapping directly affects uncertainty evaluation. To test robustness, we repeat the experiment using the sub-millimeter OptiTrack optical motion-capture system against the centimeter-level UWB system. As shown in Figures~\ref{fig:qualitative}b,~\ref{fig:candidate-evaluation}c-d and~\ref{fig:optitrack_ssim}, and Table~\ref{tab:optitrack}, the regime-dependent behavior observed on the UWB testbed reappears. D-optimality leads clearly at sparse initialization ($r=5$) with its largest SSIM margins over Uniform at the higher budgets, and it maintains its lead across the full budget range at $r=15$. At $r=10$, Uniform is slightly ahead at the smallest budgets before D-optimality overtakes it from $K=60$ onward. At the densest initialization ($r=20$), neither strategy wins consistently, as the saturated initial model leaves little room for the active stage to make a significant difference. As on the UWB testbed~\cite{casadesus2026sigspatial}, D-optimality attains a higher SSIM peak than Uniform at $r=5$, $r=10$, and $r=15$, with Uniform \rev{matching} it only when the model is saturated at $r=20$.

The absolute SSIM, PSNR, and LPIPS levels are lower with visual localization. This is not caused by the OptiTrack system itself, but rather by the lower image quality of this specific acquisition setup (nb., due to different lighting conditions in the respective capture environment), a drop that affects both D-optimality and Uniform almost equally. The overall advantage of D-optimality is therefore preserved. \rev{At} sparse initialization ($r=5$), \rev{D-optimality shows} improvements of $+0.32$ dB PSNR, $+0.0046$ SSIM, and $-0.0042$ LPIPS over the baseline. \rev{The benefit of D-optimality is hence observed in both the radio and the visual positioning setup. As the lighting conditions also differ between the two setups, this comparison does not isolate the effect of localization accuracy.}

\begin{table}[!t]
\centering
\caption{D-optimality vs Uniform with OptiTrack localization on BW, by initialization density $r$ (mean $\pm$ std over $\bm{K\in\{20,40,60,80,100\}}$ and three repetitions, $\bm{n=15}$ per cell).}
\label{tab:optitrack}
\scriptsize
\begin{tabular}{llccc}
\toprule
$r$ & Method & PSNR$\uparrow$ & SSIM$\uparrow$ & LPIPS$\downarrow$ \\
\midrule
\multirow{2}{*}{5}
 & Uniform & 27.09\,$\pm$\,0.18 & 0.9484\,$\pm$\,0.0015 & 0.0545\,$\pm$\,0.0013 \\
 & D-opt   & \textbf{27.41\,$\pm$\,0.25} & \textbf{0.9530\,$\pm$\,0.0035} & \textbf{0.0503\,$\pm$\,0.0022} \\
\midrule
\multirow{2}{*}{10}
 & Uniform & 27.53\,$\pm$\,0.16 & 0.9546\,$\pm$\,0.0016 & 0.0533\,$\pm$\,0.0020 \\
 & D-opt   & \textbf{27.56\,$\pm$\,0.31} & \textbf{0.9550\,$\pm$\,0.0030} & \textbf{0.0523\,$\pm$\,0.0022} \\
\midrule
\multirow{2}{*}{15}
 & Uniform & 27.63\,$\pm$\,0.18 & 0.9583\,$\pm$\,0.0014 & 0.0511\,$\pm$\,0.0011 \\
 & D-opt   & \textbf{27.82\,$\pm$\,0.23} & \textbf{0.9591\,$\pm$\,0.0015} & \textbf{0.0503\,$\pm$\,0.0012} \\
\midrule
\multirow{2}{*}{20}
 & Uniform & 27.86\,$\pm$\,0.09 & \textbf{0.9602\,$\pm$\,0.0010} & \textbf{0.0508\,$\pm$\,0.0011} \\
 & D-opt   & \textbf{27.87\,$\pm$\,0.10} & 0.9601\,$\pm$\,0.0009 & 0.0509\,$\pm$\,0.0011 \\
\bottomrule
\end{tabular}
\vspace{-1mm}
\end{table}

\section{Discussion and Conclusion}
\label{sec:limitations}

We presented an uncertainty-aware object-centric active reconstruction pipeline linking sensing decisions to geometric uncertainty. Extending our preliminary evaluations presented in~\cite{casadesus2026sigspatial}, experiments on real UAV data demonstrate how varying initialization densities dictate the margin for active improvement, with D-optimality emerging as the most consistent view-selection criterion across localization and camera modalities, and image budgets. In~\cite{casadesus2026sigspatial}, regional validation improved metrics despite fewer images, and masked 3DGS reduced primitive counts by up to $\sim$12$\times$, accelerating in-mission fitting. Crucially, D-optimality's advantage over the uniform baseline is \rev{observed} under both centimeter-level radio (UWB) and sub-millimeter visual (OptiTrack) localization. These findings indicate that uncertainty-guided image acquisition \rev{can improve} reconstruction quality under limited budgets. Extensions include adaptive budgeting, multi-UAV cooperative acquisition \cite{bugelnig2026adaptive}, and point cloud-based approaches \cite{veresvitalyos2025neural}.

\section*{Acknowledgments}
This work was supported by the European Union's Horizon Europe programme (grant nº 101192521 - MultiX project). This work was also supported by the Departament de Recerca i Universitats under the frame of the RESILICAT project.

\bibliographystyle{ieeetr}  
\bibliography{references}

\end{document}